\documentclass[11pt]{article}
\usepackage[margin=1in]{geometry}
\usepackage{authblk}
\usepackage[round,authoryear]{natbib}
\usepackage{microtype}

\usepackage{amsmath,amssymb}
\usepackage{booktabs,multirow}
\usepackage{graphicx,subcaption}
\usepackage{algorithm,algpseudocode}
\usepackage{xcolor}
\usepackage{hyperref}
\usepackage{url}
\usepackage[capitalize,noabbrev]{cleveref}

\graphicspath{{figures/}}

\newcommand{\R}{\mathbb{R}}
\newcommand{\code}[1]{\texttt{#1}}

\title{Curvature-Regularized KANs Outperform Tuned MLPs
on Raw Tabular Features}

\author[1]{Ben S. Southworth%
  \thanks{Corresponding author: southworth@lanl.gov}}
\author[1]{Daniel McBride}
\author[2]{Annie Lu}

\affil[1]{Theoretical Division,
Los Alamos National Laboratory}
\affil[2]{Department of Mathematics,
University of California, Los Angeles}

\date{}

\begin{document}

\maketitle

\begin{abstract}
Kolmogorov--Arnold networks (KANs) replace the linear maps and fixed activations of a multilayer
perceptron (MLP) with learned univariate functions on every edge. This seems a natural fit for tabular data,
but the evidence that they outperform a well-tuned MLP is mixed. We compare KANs with MLPs and
XGBoost, each tuned over size, learning rate and regularization, on 18 tables of up to ten million
rows. We regularize the KAN by the curvature penalty of penalized splines, applied to every
B-spline edge function, and find that this penalty is what lets the KAN surpass the MLP. On HIGGS, the
penalized KAN reaches a test accuracy of 0.7956 against 0.7887 for the best tuned MLP and 0.7801
for XGBoost, and without the penalty it falls below the MLP. More broadly, when the penalized KAN wins depends
on the representation of the inputs. Five of our datasets come in matched versions that describe
the same events either by raw measurements or by features derived from them, and in all five the
lead of the KAN over the MLP is larger on the raw version, where it persists or grows, than on
the derived one, where it vanishes or reverses; on HIGGS, the KAN reaches 0.7943 from the 21 raw
features alone. On datasets with engineered features, counts or categorical codes, the KAN
typically ties or loses. Training on a hierarchy of refined knot grids reduces sensitivity to
the penalty weight and improves reliability across seeds in our comparisons. Where the KAN
wins by the largest margins, it uses 5 to 23 times fewer parameters and reaches the MLP's
validation score 3 to 12 times sooner.
\end{abstract}

\section{Introduction}
\label{sec:intro}

Tabular data arise across science and industry. For classification and regression on tables, gradient-boosted
decision trees (GBDTs) such as XGBoost \citep{chen2016xgboost} are often a strong default choice \citep{shwartzziv2021tabular,grinsztajn2022why,mcelfresh2023when},
and where neural networks are competitive, the network is almost always a multilayer
perceptron (MLP). Much of the recent progress in tabular deep learning has been built on top of
an MLP backbone; well-tuned regularization
\citep{kadra2021welltuned}, embeddings of the numerical features \citep{gorishniy2022on},
refined default recipes \citep{holzmuller2024better} and parameter-efficient ensembles
\citep{gorishniy2025tabm} all improve a plain MLP, and attention-based models
\citep{gorishniy2021revisiting} use MLP blocks as well. Each of these techniques acts on the
inputs, the training recipe or the ensemble, and is in principle composable with other backbones as well.
Here we instead focus on the choice of backbone and whether
a Kolmogorov--Arnold network can outperform a carefully tuned MLP on tabular data, and if so, on which data and why.

Kolmogorov--Arnold networks (KANs) \citep{liu2024kan}, motivated by the Kolmogorov--Arnold
representation theorem \citep{kolmogorov1957representation}, replace the learned linear map and
fixed nonlinearity of an MLP layer with a learned univariate function on every edge, expanded
in a B-spline basis on a grid of $N_K$ knot intervals, and sum these functions at the nodes. A KAN is a
natural model for learning tabular data: the first layer applies a learned one-dimensional
transformation to every feature, much like the numerical embeddings that improve MLPs
\citep{gorishniy2022on}, and deeper layers compose further univariate functions of the sums.
The evidence for KANs on tabular data is, however, mixed. Early benchmarks reported KANs as
better than or comparable to MLPs, particularly on datasets with many rows, though usually at
higher computational cost
\citep{poeta2024a,toledo2026statistical}, and a number of KAN-based tabular architectures and hybrids have since been
proposed \citep[e.g.,][]{gao2024tabkanet,eslamian2025tabkan,zhang2026kmlp}. On the other hand, the parameter- and FLOP-matched comparison of \citet{yu2024kan} found that MLPs generally outperform KANs on machine-learning tasks other than symbolic formula fitting. Application studies found comparable classification performance in high-energy physics \citep{erdmann2025kan} and comparable noise robustness in astronomical data once the MLP was regularized \citep{sestak2026kolmogorovarnold}. However, many of these comparisons train both models with a common recipe and tune neither extensively. A recent exception is the clinical benchmark of \citet{wodzinski2026kolmogorovarnold}, which employs nested hyperparameter optimization and finds comparable overall performance, with some KAN variants performing better on severely imbalanced datasets.

In this paper we compare KANs and MLPs, both tuned over width, depth, learning rate and
regularization, at the million-row scale where networks are most competitive with trees. We
find that the efficacy of the KAN largely hinges on how its learned edge functions are regularized. On a fine knot grid, a B-spline edge function can approximate a wide range of univariate functions, making the KAN expressive as a model, and the compact support of
the basis functions leads to better conditioning of KANs than of comparable MLPs
\citep{wang2024on,southworth2026multilevel}. However, the compact support also lets a fine grid rapidly fit individual training points, or sharp local features of the hidden-layer inputs. Without control of its curvature, a KAN on noisy tabular data can therefore overfit, or converge to a high-curvature fit that generalizes poorly and stalls early. A classical approach to controlling spline curvature is the O'Sullivan penalized spline, which adds the integrated squared second derivative of the spline to the loss
\citep{osullivan1986statistical,wand2008semiparametric}. We apply this penalty to every edge function of a deep KAN and use it as the only regularizer of the network.
With the penalty, a KAN of three hidden layers outperforms a tuned MLP and XGBoost on several
large physics datasets; without it, the same KAN is not better than the MLP. Curvature penalties on KAN activations have recently been proposed to make the learned functions smooth and interpretable while preserving accuracy \citep{bagrow2026kans}. Related approaches include coefficient-difference penalties in scientific models built from KANs \citep{fan2025scientificallyinterpretable} and RKHS regularization in KAN-inspired architectures \citep{chen2026wahkon}. Here we investigate the role of curvature regularization in large-scale classification and find that it is what separates a KAN that beats a tuned MLP from one that ties it or underperforms. The penalty also pairs naturally with training on a sequence of refined grids
\citep{liu2024kan,rigas2024adaptive,actor2025leveraging,southworth2026multilevel}. Being a
functional of the edge functions, it is unchanged when a coarse-grid model is interpolated exactly
onto a finer grid, so one penalty weight regularizes every level of the hierarchy in the same
way.

\paragraph{Contributions.} This paper demonstrates a simple and robust training recipe for KANs applied to tabular data, and identifies a broad category of classification problems on which it can outperform tuned MLPs. We compare KANs against MLPs tuned over width (up to 2048), depth, learning rate, dropout and weight decay, and against tuned XGBoost, on tables of up to ten million rows, with five seeds and model
selection on validation data only. When training the KAN, we adapt the penalized-spline curvature penalty to
regularize every edge of a deep KAN, and show that it is the deciding factor in the comparison of KANs and MLPs. Its absence manifests in two ways: classical overfitting on a smaller dataset, and on a large
dataset a high-curvature fit that validates worse at equal training loss and stops early. Additionally, training the KAN on a hierarchy of grids makes its optimization robust to the choice of the penalty weight and more reliable across seeds than training on the finest grid alone, at no extra cost.

From these results, we identify a broad regime in which KANs outperform tuned MLPs and GBDT: problems where the inputs are raw continuous measurements, there are
millions of training rows, and the target is a smooth composition of low-dimensional functions of the inputs, such as in collider event classification from particle kinematics.
Our experiments indicate that KANs typically tie or lose on problems where the inputs are already engineered features, counts or categorical codes, or where the
target is a noisy ranking. Several of our datasets come in matched pairs, with the same events described either by raw measurements or by derived physics features, and these pairs isolate the effect: the advantage of the KAN on the raw inputs vanishes or reverses on the engineered inputs of the same events. For example, on full HIGGS \citep{baldi2014searching, whiteson2014higgs}, the KAN reaches a test accuracy of 0.7956, compared with 0.7887 for the best of a large grid of tuned MLPs and 0.7801 for tuned XGBoost.

Where the KAN is more accurate, it is often also smaller and faster to train. Only $p + 1$ B-splines of degree $p$ are nonzero at any point, so the arithmetic of a KAN layer is independent of the grid size, and with a compiled closed-form evaluation of the basis, an epoch of a KAN costs no more than an epoch of an MLP of similar accuracy. On the collider datasets where the KAN wins by the largest margins, it does so with 5 to 23 times fewer parameters than the selected MLP, and it reaches the best validation accuracy of that MLP 3 to 12 times sooner in wall-clock time. On this class of data the KAN is thus both the more accurate and the cheaper backbone.

The remainder of the paper is organized as follows. \Cref{sec:method} describes the KAN, the
curvature penalty, the multilevel training and its implementation. \Cref{sec:results} describes
the data and the baselines and presents the comparison on all datasets, the role of the penalty, the cost, and the effect of multilevel
training, and conclusions are discussed in \Cref{sec:conclusions}.

\section{Method}
\label{sec:method}

This section describes the KAN and its inputs (\Cref{sec:method:kan}), the curvature penalty
(\Cref{sec:method:penalty}), the multilevel training and its schedule
(\Cref{sec:method:multilevel}) and its implementation (\Cref{sec:method:implementation}); the
baselines and the tuning protocol are part of the experimental setup (\Cref{sec:results:setup,app:setup}).

\subsection{Network and inputs}
\label{sec:method:kan}

A KAN layer maps an input feature vector $\mathbf x \in \R^{F}$ to output $\mathbf y \in \R^{O}$ by
\begin{equation}
  y_o = \sum_{i=1}^{F} \phi_{oi}(x_i), \qquad
  \phi_{oi}(x) = \sum_{j=1}^{N_K+p} c_{oij} B_j(x),
  \label{eq:kan-layer}
\end{equation}
where $B_1, \dots, B_{N_K+p}$ are the B-splines of degree $p$ on $N_K$ uniform knot intervals of
$[0, 1]$, with $p$ extension knots on either side \citep{deboor1978practical}. The coefficients
$\{c_{oij}\}$ are the only trainable parameters, with $O F (N_K + p)$ per layer. Unlike the original KAN
\citep{liu2024kan}, we add no linear or base-activation term to the edge functions. We use $p =
2$ and keep the knots fixed. A network has three hidden layers of width $w$, $[d, w, w, w,
d_\text{out}]$, and a sigmoid after each hidden layer, so that the
inputs of every layer lie in the domain $[0, 1]$ of its splines. The output layer has no
sigmoid and returns the logits, or the standardized target in regression.

The first layer also needs its inputs in $[0, 1]$. On every dataset, a numerical feature value
$x$ enters the KAN as $\hat F(x)$, where $\hat F$ is the empirical cumulative distribution function
of the training values of the feature (with a small noise to break ties), so that $\hat F(x)$ is
the fraction of training values below $x$. The training values of every feature are then
approximately uniform on $[0, 1]$ and spread nearly evenly over the intervals of a uniform grid. With this normalization, trainable knot locations made no difference in our early experiments. The MLP instead follows the quantile transform that
\citet{gorishniy2021revisiting} use for MLPs, which makes the training values approximately
standard normal by inputting $\Phi^{-1}(\hat
F(x))$, where $\Phi$ is the standard normal CDF. Binary features enter as $\{0, 1\}$, and the GBDT takes the untransformed features. Weights are initialized on the coarsest grid only (\Cref{sec:method:multilevel}). We draw
$\{c_{oij}\} \sim N(0, \sigma^2)$ with $\sigma = s / \sqrt{F \beta}$, where $s$ is chosen and $\beta = \mathbb
E[\sum_j B_j(x)^2]$ for $x$ uniform on $[0, 1]$, so that an output of the layer has standard
deviation about $s$. Weights for each layer are then rescaled in turn so that the layer output has standard deviation exactly $s$ on a batch of 4096 training rows, adapting the layer-sequential unit-variance (LSUV) initialization of \citet{mishkin2016all}. A KAN layer is linear in its own coefficients, so one
rescaling pass is exact. We set $s = 0.5$ in the hidden layers and $s = 0.1$ at the output, leading to a
nearly flat initial function.

\subsection{Curvature penalty}
\label{sec:method:penalty}

We train the KAN on the loss
\begin{equation}
  J(\mathbf c) = \mathcal L(\mathbf c) + \lambda P(\mathbf c), \qquad
  P(\mathbf c) = \frac{1}{N_E} \sum_{\ell} \sum_{o, i} \int_0^1 \bigl(\phi_{oi}''(x)\bigr)^2 dx,
  \label{eq:penalty}
\end{equation}
where $\mathcal L$ is the data loss (cross entropy, or mean squared error in regression), the
sum runs over every edge of every layer, and $N_E$ is the number of edges. For a single spline, $\int (f'')^2$ is the curvature penalty of the smoothing spline and the penalized regression spline \citep{osullivan1986statistical,wand2008semiparametric}, and for quadratic splines on uniform knots it is equivalent, up to a grid-dependent scaling factor, to the second-difference penalty of the P-spline \citep{eilers1996flexible}. Indeed,
for $p = 2$ on uniform knots of spacing $h = 1/N_K$, $\phi''$ is constant on each interval and
equal to the second difference of the coefficients divided by $h^2$, so the integral is exact,
\begin{equation}
  \int_0^1 \bigl(\phi_{oi}''(x)\bigr)^2 dx = N_K^3 \sum_{k=1}^{N_K}
  \bigl(c_{oi,k+2} - 2 c_{oi,k+1} + c_{oi,k}\bigr)^2 .
  \label{eq:penalty-diff}
\end{equation}
The penalty is therefore the P-spline difference penalty applied to every edge of a deep network,
with the weight $N_K^3$ making it a functional of the edge function rather than of its
coefficients. Three properties matter for its use here. First, its null space is the affine
functions, so it penalizes curvature without shrinking the magnitude or slope of an edge
function, and in the limit $\lambda \to \infty$ a KAN with the penalty does not reduce to the zero
function but to a composition of affine maps and sigmoids. Second, being a functional of
$\{\phi_{oi}\}$, $P$ is invariant under exact interpolation of a KAN model onto a finer knot grid
(\Cref{sec:method:multilevel}), so one $\lambda$ regularizes every level in the same way (weight
decay does not have this property).
Third, the mean over edges
keeps $\lambda$ on one scale across widths and depths. The penalty is the only regularizer of the
KAN; we use no dropout or weight decay.

For fixed knots, \cref{eq:penalty-diff} is a constant quadratic form $\mathbf c_{oi}^\top K
\mathbf c_{oi}$ per edge, with $K = N_K^3 D^\top D$ and $D \in \R^{N_K \times (N_K + 2)}$ the second-difference matrix, whose
rows are $(1, -2, 1)$ shifted along the diagonal. We add its
gradient $2 \lambda K \mathbf c_{oi} / N_E$ to the gradient of the data loss after the backward
pass, which costs one small matrix product per layer instead of a pass of automatic
differentiation through the penalty.

\subsection{Multilevel training}
\label{sec:method:multilevel}

Following \cite{southworth2026multilevel}, we train the KAN on a sequence of knot grids, $N_K = 3, 6,
12$. Each refinement inserts a knot at the midpoint of every interval, and the coefficients on the
finer grid are obtained exactly by analytic knot insertion \citep{boehm1980inserting}, $\mathbf
c^{(2N_K)}_{oi} = T \mathbf c^{(N_K)}_{oi}$ for a fixed matrix $T$. The network function, the data
loss and the penalty are the same before and after the refinement.
We interpolate the state of each level with the lowest validation loss, rather than its
final state, which on noisy tabular data has often begun to overfit, and start each level with a
new Adam state. 

The learning rate of every level follows a warmup--stable--decay (WSD) schedule
\citep{hu2024minicpm,hagele2024scaling}. In those works the decay starts at a step fixed in
advance; here a plateau test on the validation loss starts it, and the end of the decay ends the
level. A
learning-rate multiplier rises linearly from 0.1 to 1 over the first two epochs and is then held at 1 until a decay or refinement is triggered. During the stable phase we track $e_k$, the exponential moving average
(rate 0.2) of the logarithm of the validation loss after epoch $k$ of the level, and the level has
stalled once $e_{k-n} - e_k < \tau$ has held for $m$ consecutive epochs. Following \citet{southworth2026adaptive}, a stall initiates a cosine learning rate decay to $0.1$ times the peak over $\mathrm{clip}(0.1 k, 5, 20)$ epochs, after which the KAN model is refined (except on the finest level). On the coarse levels the stall test is loose, using $n = 5$, $\tau = 0.025$ and $m = 1$, so
that a coarse level ends once its validation loss falls by less than about 0.5\% per epoch, with
a budget of 40 epochs per level. On the finest level the
test is long and strict, $n = 20$, $\tau = 0.002$ and $m = 5$, and the decay is a cosine over 30
epochs to $0.01$ times the peak. After it the learning rate is held at the floor, and training
stops once the validation loss has not improved for 10 epochs, or when the total budget of 300
epochs over all levels is used. A level that has not stalled before the end of its budget decays
so as to end at the budget. The reported model is the state with the best validation metric
(accuracy, or root-mean-square error in regression) over all levels and epochs, and its test
score is the one we report. \Cref{alg:multilevel} summarizes the training.

\begin{algorithm}[t]
\caption{Multilevel KAN training (\code{kan\_ml}).}
\label{alg:multilevel}
\begin{algorithmic}[1]
  \State Build the KAN on $N_{K,0} = 3$ and initialize it by LSUV on 4096 training rows
  \For{$l = 0, 1, 2$}
    \If{$l > 0$} prolong the lowest-validation-loss state of level $l-1$ exactly to $N_{K,l} = 2 N_{K,l-1}$ \EndIf
    \State New Adam state; coarse ($l < 2$) or final ($l = 2$) stall test and budget
    \Repeat
      \State One epoch of Adam on $\mathcal L + \lambda P$ at the WSD learning rate
      \State Evaluate on the validation split and update the stall test
      \State Keep the lowest-validation-loss state of the level and the best-validation-metric state overall
    \Until{the decay after the stall is done (coarse), or the tail stops or the budget is used (final)}
  \EndFor
  \State \Return the best-validation-metric state and its test score
\end{algorithmic}
\end{algorithm}

The single-level control (\code{kan\_single}) is the same network trained on $N_K = 12$ alone,
initialized by LSUV on that grid, with the schedule of the finest level and the same budget of
300 epochs.

\subsection{Implementation}
\label{sec:method:implementation}

For a batch of $N$ rows, a KAN layer evaluates all $N_K + p$ basis functions of every input into
a dense $N \times F \times (N_K + p)$ tensor and contracts it with the coefficients, reshaped to an
$O \times F(N_K + p)$ matrix, in a single matrix product. The basis is computed directly
in closed form for efficiency. On a fixed $[0,1]$ interval, the knots are $t_k = (k - p) h$ for $k = 0, \dots, N_K + 2p$, where the $N_K + 1$ knots of
$[0, 1]$ are extended uniformly by $p$ knots on either side, so that every
$B_j$ is a translate of the same cardinal B-spline. For $p = 2$,
\begin{equation}
  B_j(x) = M(x/h - j + 3), \qquad
  M(r) = \begin{cases}
    r^2/2, & 0 \le r < 1, \\
    3/4 - (r - 3/2)^2, & 1 \le r < 2, \\
    (3 - r)^2/2, & 2 \le r < 3, \\
    0, & \text{otherwise},
  \end{cases}
  \label{eq:cardinal}
\end{equation}
for $j = 1, \dots, N_K + 2$, so that $B_j$ is supported on $[t_{j-1}, t_{j+2})$. The two splines at
each end, $B_1, B_2$ and $B_{N_K+1}, B_{N_K+2}$, are supported partly outside $[0, 1]$ and enter only
through their restriction to it; the basis still sums to one on $[0, 1]$, the sigmoid and $\hat F$
keep every input inside, and \cref{eq:penalty-diff} integrates over $[0, 1]$ only. The evaluation
is a short chain of elementwise selections. In PyTorch's default eager execution, this chain and
its backward pass dominate the cost of a step. Under \code{torch.compile}
\citep{ansel2024pytorch} the selections and their backward pass are fused into a few kernels that
recompute intermediate values instead of storing them, which makes a training step of a $[192]^3$
KAN at $N_K = 12$ 7.6 times faster than the default eager evaluation, with $4.5\times$ less memory. We compile with static shapes, one graph per tensor shape, since a single
dynamic-shape graph shared across grid sizes was 1.6 times slower on the finest level. The
gradient of the penalty is added by hand (\Cref{sec:method:penalty}), and the LSUV
initialization needs one forward pass. With these choices one epoch of 1M rows of HIGGS takes
0.57~s for a $[192]^3$ KAN at $N_K = 12$, against 0.63~s for an MLP $[1024]^3$, and the epoch time
of the KAN is nearly constant for widths 48 to 192 and $N_K = 3$ to 12, since the matrix product is
not the bottleneck at these sizes. The compile takes a few seconds per process and is excluded
from the reported times (\Cref{app:protocol}).

\section{Results}
\label{sec:results}

We compare the multilevel KAN (\code{kan\_ml}, \Cref{alg:multilevel}), its single-level control
(\code{kan\_single}), a tuned MLP, and tuned XGBoost on 18 tables built from nine datasets, most
of them from particle physics, and five of which come in matched versions that describe the same
events by raw measurements or by derived features. \Cref{sec:results:setup} describes the data,
the baselines and the protocol. \Cref{sec:results:accuracy} compares the accuracy of the four
families and identifies the data on which the KAN wins. \Cref{sec:results:penalty} shows that the
curvature penalty is what enables KANs to outperform MLPs, \Cref{sec:results:cost} compares the cost in
parameters and wall-clock time, and \Cref{sec:results:multilevel} isolates the effect of the
multilevel training.

\subsection{Experimental setup}
\label{sec:results:setup}

\begin{table}[t]
\centering
\caption{Datasets. For the matched versions, the features column gives the raw and the derived
columns that we train on separately; ``mass'' is the mass hypothesis that HEPMASS supplies as an
input. HIGGS, SUSY, HEPMASS, Covertype and Microsoft use standard test sets; the other splits are
random (stratified on jets).}
\label{tab:datasets}
\small
\setlength{\tabcolsep}{4pt}
\begin{tabular}{lllrrrl}
\toprule
Dataset & Task & Features & Train & Validation & Test & Source \\
\midrule
HIGGS & binary & 28: 21 raw, 7 derived & 10M & 500k & 500k & \citet{baldi2014searching} \\
HEPMASS & binary & 28: 22 raw, 5 derived, mass & 6.5M & 500k & 3.5M & \citet{baldi2016parameterized} \\
SUSY & binary & 18: 8 raw, 10 derived & 4M & 500k & 500k & \citet{baldi2014searching} \\
ATLAS & binary & 30: 17 primitive, 13 derived & 618k & 100k & 100k & \citet{atlas2014higgsdata} \\
Q/G raw & binary & 90: 30 constituents & 1.6M & 200k & 200k & \citet{komiske2018energy} \\
Q/G EFP & binary & 57: 4 observables, 53 EFPs & 1.6M & 200k & 200k & \citet{komiske2017energy} \\
\midrule
SDSS & regression & 10 magnitudes & 2.09M & 262k & 262k & \citet{abdurrouf2022seventeenth} \\
Covertype & 7 classes & 54: 10 numerical, 44 binary & 372k & 93k & 116k & \citet{blackard1999comparative} \\
Microsoft & regression & 136: 131 numerical, 5 binary & 723k & 235k & 242k & \citet{qin2013introducing} \\
Jets & 5 classes & 16 jet observables & 581k & 83k & 166k & \citet{duarte2018fast} \\
\bottomrule
\end{tabular}
\end{table}

\Cref{tab:datasets} lists the data. Many are related to particle physics: simulated collider events in
which a signal process is to be separated from its background (HIGGS, HEPMASS, SUSY and ATLAS), and
quark against gluon jets (Q/G). Each of these comes in matched versions that describe the same
events, with the same rows and splits, either by raw measurements (momenta and angles of the
reconstructed objects or of the jet constituents; ``low'', ``primitive'', ``raw'') or by features
that physicists derive from them (invariant masses, jet observables and energy flow polynomials;
``high'', ``derived'', ``EFP''), so that they isolate the effect of the input representation. The remaining datasets are
photometric redshift regression (SDSS), forest cover type classification (Covertype), Microsoft (relevance regression, scored by
root-mean-square error, RMSE) and jet tagging from engineered substructure observables (Jets). \Cref{app:data} describes each dataset, and \Cref{app:synth} describes a synthetic control with a known smooth target.

The MLP has ReLU activations, takes the quantile-normal transform of the same features
(\Cref{sec:method:kan}), and is trained
with the same WSD schedule, stall test, final decay, checkpoint and budget of 300 epochs, so that
the two families differ only in the network architecture and its regularizer. We tune the MLP over depth (3 to 6
hidden layers), width (512 to 2048), learning rate, dropout and weight decay; the KAN over width (96 to 384), learning rate and curvature penalty weight $\lambda$; and XGBoost
\citep{chen2016xgboost} over depth, learning rate, subsampling, and regularization, with
early stopping. On jets, both network grids extend to smaller widths. We call one point of a tuning grid, a network with its learning rate and regularization, a configuration. Every choice is made on the validation split. The reported configuration of each family is the one with the best mean validation score
over five seeds (three on Microsoft), and we report the mean and standard deviation of its test
score; whenever the best learning rate lay at an end of its grid, we ran the next value out, for
every family alike. Each network trains on one GPU (half an AMD MI250), and the
reported times exclude the compilation of the basis. \Cref{app:setup} gives the parameter grids and full training and tuning protocol.

\subsection{Accuracy}
\label{sec:results:accuracy}

\begin{table}[t]
\centering
\caption{Test accuracy (RMSE on SDSS and Microsoft, lower is better) of the configuration with the best
mean validation score in each family, as mean $\pm$ standard deviation over five seeds (three
on Microsoft); XGBoost is at seed 0. Bold marks the best mean of each row. $\Delta$ is the
multilevel KAN minus the best of the MLP and XGBoost, signed so that a positive value favors
the KAN. The matched versions of each dataset describe the same events by all features, by the
raw features only (``low'', ``primitive'', ``raw'') or by the derived features only (``high'',
``derived'', ``EFP'').}
\label{tab:main}
\small
\begin{tabular}{llllll r}
\toprule
Dataset & Features & \code{kan\_ml} & \code{kan\_single} & MLP & XGBoost & $\Delta$ \\
\midrule
\multirow{3}{*}{HIGGS} & all & \textbf{0.7956}$\pm$0.0010 & 0.7944$\pm$0.0011 & 0.7887$\pm$0.0005 & 0.7801 & $+$0.0069 \\
 & low & \textbf{0.7943}$\pm$0.0009 & 0.7931$\pm$0.0007 & 0.7885$\pm$0.0004 & 0.7461 & $+$0.0058 \\
 & high & 0.7182$\pm$0.0001 & 0.7182$\pm$0.0002 & \textbf{0.7195}$\pm$0.0002 & 0.7191 & $-$0.0013 \\
\midrule
\multirow{3}{*}{HEPMASS} & all & \textbf{0.8882}$\pm$0.0002 & 0.8879$\pm$0.0002 & 0.8864$\pm$0.0005 & 0.8800 & $+$0.0018 \\
 & low & \textbf{0.8872}$\pm$0.0001 & 0.8869$\pm$0.0002 & 0.8852$\pm$0.0015 & 0.8761 & $+$0.0020 \\
 & high & \textbf{0.8268}$\pm$0.0000 & 0.8267$\pm$0.0001 & 0.8267$\pm$0.0001 & 0.8263 & $+$0.0001 \\
\midrule
\multirow{3}{*}{SUSY} & all & \textbf{0.8052}$\pm$0.0001 & 0.8051$\pm$0.0001 & 0.8050$\pm$0.0001 & 0.8037 & $+$0.0002 \\
 & low & 0.8028$\pm$0.0001 & \textbf{0.8029}$\pm$0.0000 & 0.8027$\pm$0.0001 & 0.8011 & $+$0.0001 \\
 & high & 0.7974$\pm$0.0001 & 0.7973$\pm$0.0001 & \textbf{0.7977}$\pm$0.0001 & 0.7956 & $-$0.0003 \\
\midrule
\multirow{3}{*}{ATLAS} & all & \textbf{0.8462}$\pm$0.0009 & 0.8458$\pm$0.0005 & 0.8449$\pm$0.0005 & 0.8460 & $+$0.0002 \\
 & primitive & \textbf{0.8422}$\pm$0.0004 & 0.8407$\pm$0.0007 & 0.8385$\pm$0.0008 & 0.8160 & $+$0.0037 \\
 & derived & 0.8392$\pm$0.0002 & 0.8391$\pm$0.0002 & \textbf{0.8393}$\pm$0.0002 & \textbf{0.8393} & $-$0.0001 \\
\midrule
\multirow{2}{*}{Q/G} & raw & \textbf{0.8069}$\pm$0.0004 & 0.8053$\pm$0.0004 & 0.7994$\pm$0.0010 & 0.8015 & $+$0.0054 \\
 & EFP & 0.7993$\pm$0.0001 & 0.7992$\pm$0.0001 & 0.8027$\pm$0.0002 & \textbf{0.8037} & $-$0.0044 \\
\midrule
SDSS (RMSE) & & 0.0723$\pm$0.0000 & 0.0722$\pm$0.0001 & \textbf{0.0722}$\pm$0.0001 & 0.0735 & $-$0.0002 \\
Covertype & & 0.9683$\pm$0.0005 & 0.9694$\pm$0.0005 & 0.9664$\pm$0.0003 & \textbf{0.9700} & $-$0.0017 \\
Microsoft (RMSE) & & 0.7487$\pm$0.0007 & 0.7493$\pm$0.0001 & 0.7471$\pm$0.0003 & \textbf{0.7426} & $-$0.0061 \\
Jets & & 0.7711$\pm$0.0004 & 0.7707$\pm$0.0004 & \textbf{0.7727}$\pm$0.0003 & 0.7668 & $-$0.0016 \\
\bottomrule
\end{tabular}
\end{table}

\Cref{tab:main} gives the test scores of the four families on every table. On the full versions
of the collider datasets the multilevel KAN is the most accurate model. On HIGGS it reaches
$0.7956 \pm 0.0010$, against $0.7887 \pm 0.0005$ for the best MLP and $0.7801$ for XGBoost, a
margin over the MLP of seven standard deviations (test AUC $0.8813$, against $0.8741$ and
$0.8641$). It leads the MLP by $0.0018$ on HEPMASS and by $0.0013$ on ATLAS, where it ties
XGBoost, and SUSY is a tie, with the three networks within $0.0002$ of each other.

The matched versions show where this advantage comes from. On the raw features the KAN lead persists or
grows, to $\Delta = +0.0058$ on HIGGS low, $+0.0020$ on HEPMASS low, $+0.0037$ on ATLAS primitive
and $+0.0054$ on Q/G raw, where the margin over the MLP is $0.0075$. On the derived features of
the same events it vanishes or reverses, with $\Delta$ between $-0.0013$ and $+0.0001$ on HIGGS
high, HEPMASS high, SUSY high and ATLAS derived, and $-0.0044$ on the EFPs. On ATLAS and Q/G, whose
derived features alone are as informative as the raw ones, the KAN on the raw features is more
accurate than every model on the engineered features: $0.8422$ against $0.8393$ on ATLAS and
$0.8069$ against $0.8037$ on Q/G. Going from the engineered to the raw features, the MLP loses
$0.0008$ and $0.0033$ and XGBoost $0.0233$ and $0.0022$, while the KAN gains $0.0030$ and
$0.0076$. The derived features of collider data are smooth compositions of the raw kinematics,
such as invariant masses $m_{12}^2 = 2 p_{T,1} p_{T,2} (\cosh \Delta\eta - \cos \Delta\phi)$,
built from univariate functions of the inputs combined by sums and products. A KAN can learn such local
compositions from the raw inputs, but once they are supplied as features it does not appear to have anything else to add over an MLP. XGBoost, which splits on one feature at a time, depends on engineered features most: it ties or
leads the networks on HIGGS high, ATLAS derived and the EFPs, but is clearly worse than the KAN and MLP on low/primitive features. On raw inputs of
low dimension, SUSY low (8 features) and SDSS (10 magnitudes), the three networks tie to within
$0.0002$, and on SDSS they reduce the RMSE of XGBoost by 2\%.

The KAN loses on inputs that are already engineered summaries, counts or codes. The clearest
case is the EFPs, on which every KAN setting we tried validates between $0.7990$ and $0.7997$, against a validation accuracy of
$0.8027$ for the MLP and $0.8045$ for XGBoost. The EFPs are strongly correlated, and linear classifiers on an EFP basis have been shown to perform well on quark/gluon discrimination \citep{komiske2017energy}. This suggests that the dense first layer of an MLP is well suited to this representation. On jets, whose 16 inputs are engineered substructure
observables, the MLP wins by $0.0016$, and at every model size we tried: an MLP $[56]^3$ with 7.6k parameters
reaches $0.7722$, the hls4ml reference network $[64, 32, 32]$ $0.7719$, and a KAN $[12]^3$
$0.7696$. On Microsoft, a noisy relevance target over count-valued and binary features, XGBoost
($0.7426$) leads the MLP ($0.7471$) and the KAN ($0.7487$), and on Covertype, with its 44 binary
indicators, XGBoost ($0.9700$) leads the single-level KAN ($0.9694$), the multilevel KAN
($0.9683$) and the MLP ($0.9664$).

Our baselines are at or above published results on the same datasets achieved by MLPs and tree-based methods. On full HIGGS, the tuned XGBoost of \citet{popov2020neural} reaches $0.7672$ and the GBDT of \citet{arik2021tabnet} $0.7698$, against our $0.7801$, and their MLPs reach $0.7860$ and $0.7844$, against our $0.7887$. NODE \citep{popov2020neural} at $0.7899$ and TabNet \citep{arik2021tabnet} at $0.7884$ are also below the KAN at $0.7956$, though the training protocols differ, with \citet{popov2020neural} using 8.4M training rows against our 10M. On Covertype,
\citet{gorishniy2021revisiting} report $0.962$ for a tuned MLP, $0.964$ for a ResNet, $0.969$ for
XGBoost and $0.970$ for the FT-Transformer on the same split. The deep network of
\citet{baldi2014searching} reaches a test AUC of $0.885$ on HIGGS, against $0.8813$ for the KAN,
after 200 to 1000 epochs at a batch size of 100; our networks train for 15 to 25 passes over the
training set at a batch size of 8192.

\subsection{The curvature penalty}
\label{sec:results:penalty}

\begin{table}[!htb]
\centering
\caption{The penalty weight on full HIGGS, KAN $[192]^3$ at learning rate $1.5 \cdot 10^{-3}$:
test accuracy (mean $\pm$ standard deviation over the seeds), epochs to the end of training, and
the penalty $P$ of \cref{eq:penalty} at the reported state. Five seeds at $\lambda = 10^{-3}$
and $3 \cdot 10^{-3}$, three otherwise. The best MLP reaches $0.7887 \pm 0.0005$ with weight
decay and $0.7878$ without.}
\label{tab:penalty}
\small
\begin{tabular}{l lrr lrr}
\toprule
 & \multicolumn{3}{c}{\code{kan\_ml}} & \multicolumn{3}{c}{\code{kan\_single}} \\
\cmidrule(lr){2-4} \cmidrule(lr){5-7}
$\lambda$ & test & epochs & $P$ & test & epochs & $P$ \\
\midrule
0 & 0.7838$\pm$0.0010 & 127 & 1325 & 0.7756$\pm$0.0004 & 149 & 2149 \\
$10^{-4}$ & 0.7878$\pm$0.0005 & 156 & 76 & 0.7844$\pm$0.0003 & 161 & 72 \\
$10^{-3}$ & 0.7952$\pm$0.0006 & 200 & 10 & 0.7923$\pm$0.0009 & 181 & 10 \\
$3 \cdot 10^{-3}$ & \textbf{0.7956}$\pm$0.0010 & 199 & 3.8 & \textbf{0.7944}$\pm$0.0011 & 200 & 3.8 \\
$10^{-2}$ & 0.7935$\pm$0.0001 & 241 & 1.2 & 0.7923$\pm$0.0005 & 209 & 1.2 \\
\bottomrule
\end{tabular}
\end{table}

\begin{figure}[!htb]
\centering
\includegraphics[width=0.75\textwidth]{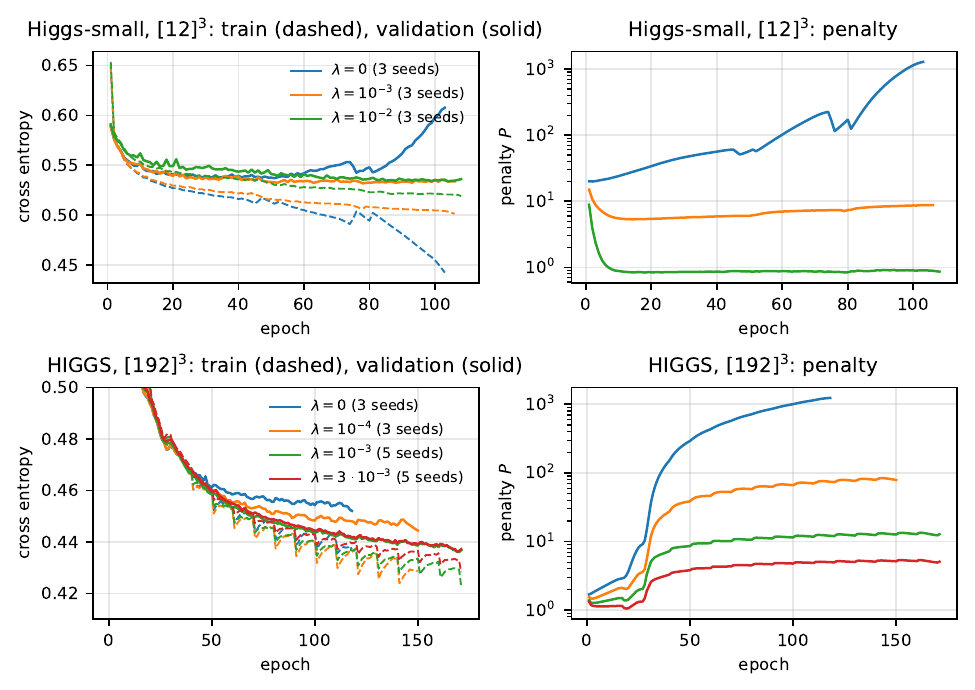}
\caption{Training (dashed) and validation (solid) cross entropy, left, and the penalty $P$,
right, against the epoch, as means over the seeds, for the multilevel KAN at several penalty
weights. Top: Higgs-small (62,751 training rows), KAN $[12]^3$ at learning rate $3 \cdot
10^{-3}$, trained with an earlier version of the schedule of \Cref{sec:method:multilevel}.
Without the penalty the validation loss turns up after its minimum while the training loss
keeps falling. Bottom: full HIGGS (10M rows), KAN $[192]^3$. Without the penalty the validation
loss lies above that of the penalized KAN at the same training loss and
flattens sooner, which ends the run earlier. The sawtooth of the training loss marks the
refinements and the learning rate decays; the jump of $P$ near epoch 30 is the refinement to
$N_K = 12$.}
\label{fig:penalty}
\end{figure}

The curvature penalty is what enables the KAN to surpass the MLP (\Cref{tab:penalty}).
Without it, on full HIGGS, the multilevel KAN and the single-level KAN finish below the MLP; with it, they gain $0.0118$ and $0.0188$, and
the multilevel KAN leads the MLP by seven standard deviations. A weight of $10^{-4}$ recovers only a
third of the gain of the multilevel KAN, and $10^{-2}$ begins to smooth the fit too much, raising the training cross entropy at the reported state from $0.419$ to $0.427$. Across datasets the best weight lies in $[10^{-3},
10^{-2}]$ except on Covertype ($3 \cdot 10^{-2}$) and Microsoft ($0.3$), so one small grid of
$\lambda$ serves widths from 96 to 384 and every level of the hierarchy
(\Cref{sec:method:penalty}). Other experiments indicate that a smaller learning rate does not substitute for the penalty (at $\lambda = 0$ and half the learning rate the KANs reach $0.7790$ and $0.7683$).

The penalty \eqref{eq:penalty} appears to act by two mechanisms, depending on the amount of data, as demonstrated in \Cref{fig:penalty}. On
Higgs-small, a subsample of HIGGS with 62,751 training rows \citep{gorishniy2021revisiting}, the unpenalized KAN
overfits in the classical sense: after its minimum on the finest grid, its validation cross
entropy rises while the training cross entropy keeps falling, and at the end the two are $0.617$
and $0.444$, with $P = 1657$. At $\lambda = 10^{-3}$ the final cross
entropies are $0.507$ and $0.534$ with $P$ near 8, and the test accuracy rises from $0.7171$ to
$0.7226$. 
On full HIGGS, with 160 times more rows, the validation loss of the unpenalized KAN
never starts to degrade. Instead it reaches a high-curvature (large $P$) fit that generalizes worse at the same training loss:
at epoch 118, the training cross entropy is $0.436$ to $0.437$ for $\lambda = 0$, $10^{-4}$ and
$10^{-3}$, but the validation cross entropy is $0.452$, $0.448$ and $0.441$. Without the penalty, $P$ \eqref{eq:penalty} jumps from about 12 to 1300 on the finest grid, the validation loss flattens sooner, and the stall test ends the run after 127 epochs instead of 200. With enough data, the high-curvature fit does not overfit as in Higgs-small, but provides a worse fit that stops early.

\subsection{Cost}
\label{sec:results:cost}

\begin{table}[t]
\centering
\caption{Test accuracy against network size: for each architecture, the configuration with the best
mean validation score over the learning rate and the regularization. Values marked $^\ast$ are
means over three to five seeds, the others single seeds. The parameter counts are those of HIGGS;
those of the KAN are counted at the KAN hierarchy level of the reported state and range over 0.16M--0.38M for
$[96]^3$ and 0.61M--1.19M for $[192]^3$ on the other sets. Bold marks the best of each row.}
\label{tab:size}
\small
\setlength{\tabcolsep}{4pt}
\begin{tabular}{l ccccc cc}
\toprule
 & \multicolumn{5}{c}{MLP} & \multicolumn{2}{c}{\code{kan\_ml}} \\
\cmidrule(lr){2-6} \cmidrule(lr){7-8}
 & $[512]^3$ & $[512]^4$ & $[1024]^3$ & $[2048]^3$ & $[2048]^4$ & $[96]^3$ & $[192]^3$ \\
Dataset & 0.54M & 0.80M & 2.13M & 8.45M & 12.65M & 0.30M & 1.11M \\
\midrule
HIGGS & 0.7856 & 0.7870 & 0.7881 & 0.7878$^\ast$ & 0.7887$^\ast$ & 0.7895$^\ast$ & \textbf{0.7956}$^\ast$ \\
HEPMASS & 0.8859 & 0.8864$^\ast$ & 0.8862$^\ast$ & 0.8858 & 0.8860$^\ast$ & 0.8881 & \textbf{0.8882}$^\ast$ \\
SUSY & 0.8050 & 0.8050$^\ast$ & 0.8049$^\ast$ & 0.8050 & 0.8049$^\ast$ & 0.8051$^\ast$ & \textbf{0.8052}$^\ast$ \\
ATLAS & 0.8453 & 0.8455$^\ast$ & 0.8449$^\ast$ & 0.8451 & 0.8445 & 0.8459$^\ast$ & \textbf{0.8462}$^\ast$ \\
ATLAS primitive & 0.8365 & 0.8382 & 0.8380 & 0.8382$^\ast$ & 0.8377 & \textbf{0.8423}$^\ast$ & 0.8422$^\ast$ \\
ATLAS derived & \textbf{0.8393}$^\ast$ & 0.8390 & 0.8391$^\ast$ & 0.8385 & 0.8388 & 0.8392$^\ast$ & 0.8392$^\ast$ \\
Q/G raw & 0.7993$^\ast$ & 0.7984 & 0.7981 & 0.7994$^\ast$ & 0.7987 & \textbf{0.8069}$^\ast$ & 0.8061 \\
Q/G EFP & 0.8023 & 0.8024 & 0.8026$^\ast$ & \textbf{0.8027} & \textbf{0.8027}$^\ast$ & 0.7992 & 0.7993$^\ast$ \\
\bottomrule
\end{tabular}
\end{table}

\begin{table}[t]
\centering
\caption{Training time of selected configurations of \Cref{tab:main}: the gain in test accuracy of the
multilevel KAN over the MLP (in RMSE on SDSS and Microsoft), the trainable parameters of the
reported models, the mean time to the best validation epoch, and the mean time for the KAN to
reach the best mean validation score of the MLP, with the speedup of the KAN to that score. Top:
tables on which the KAN leads the MLP. Bottom: ties and losses, on which the KAN reaches the
validation score of the MLP only on SUSY, in 2 of 5 seeds. Times exclude compilation
(\Cref{app:protocol}).}
\label{tab:cost}
\small
\begin{tabular}{l r rr rr rr}
\toprule
 & & \multicolumn{2}{c}{parameters} & \multicolumn{2}{c}{time to best (s)} & \multicolumn{2}{c}{to MLP score} \\
\cmidrule(lr){3-4} \cmidrule(lr){5-6} \cmidrule(lr){7-8}
Dataset & gain & KAN & MLP & KAN & MLP & KAN (s) & speedup \\
\midrule
HIGGS & $+$0.0069 & 1.11M & 12.65M & 109 & 440 & 71 & 6.2 \\
HIGGS low & $+$0.0058 & 1.09M & 12.64M & 157 & 466 & 143 & 3.3 \\
HEPMASS & $+$0.0018 & 1.11M & 0.80M & 90 & 47 & 61 & 0.8 \\
HEPMASS low & $+$0.0020 & 1.10M & 12.64M & 82 & 451 & 44 & 10.3 \\
ATLAS & $+$0.0013 & 0.64M & 2.13M & 23 & 8 & 21 & 0.4 \\
ATLAS primitive & $+$0.0037 & 0.62M & 3.17M & 37 & 205 & 23 & 8.8 \\
Q/G raw & $+$0.0075 & 0.38M & 8.58M & 53 & 151 & 13 & 11.5 \\
\midrule
SUSY & $+$0.0002 & 1.08M & 0.80M & 98 & 71 & 80 (2/5) & 0.9 \\
ATLAS derived & $-$0.0001 & 0.28M & 0.53M & 106 & 31 & & \\
Q/G EFP & $-$0.0034 & 1.19M & 12.71M & 105 & 1124 & & \\
SDSS & $-$0.0002 & 0.27M & 0.53M & 121 & 94 & & \\
Microsoft & $-$0.0016 & 0.44M & 0.35M & 37 & 67 & & \\
Jets & $-$0.0016 & 0.16M & 0.14M & 31 & 56 & & \\
\bottomrule
\end{tabular}
\end{table}

\begin{figure}[t]
\centering
\includegraphics[width=0.75\textwidth]{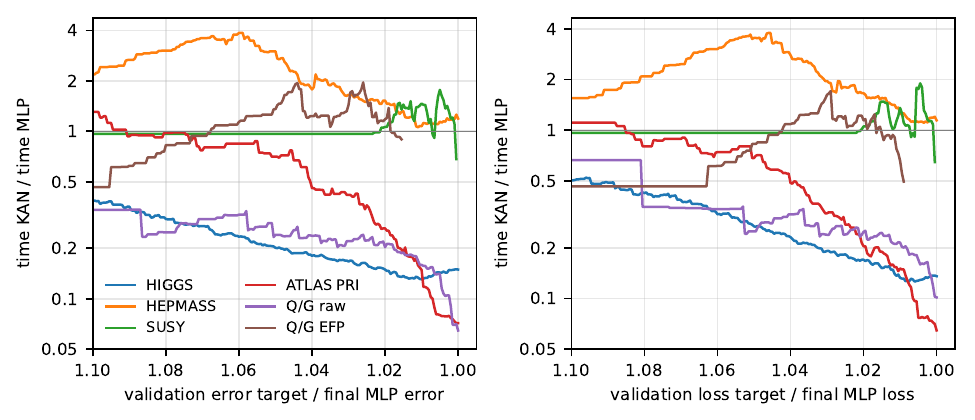}
\caption{Wall-clock time for the multilevel KAN to reach a validation error (left) or loss
(right), divided by the time for the MLP to reach it, against the target as a multiple of the
final value of the MLP, for the selected configurations of \Cref{tab:main}. Times are those at which the
mean over five seeds of the best-so-far value first reaches the target. Each line ends at the
worse of the two final values: at 1 where the KAN ends below the MLP, and above 1 on the EFPs.
Below the gray line at $y=1$ the KAN is faster.}
\label{fig:convergence}
\end{figure}

\begin{figure}[t]
\centering
\includegraphics[width=0.9\textwidth]{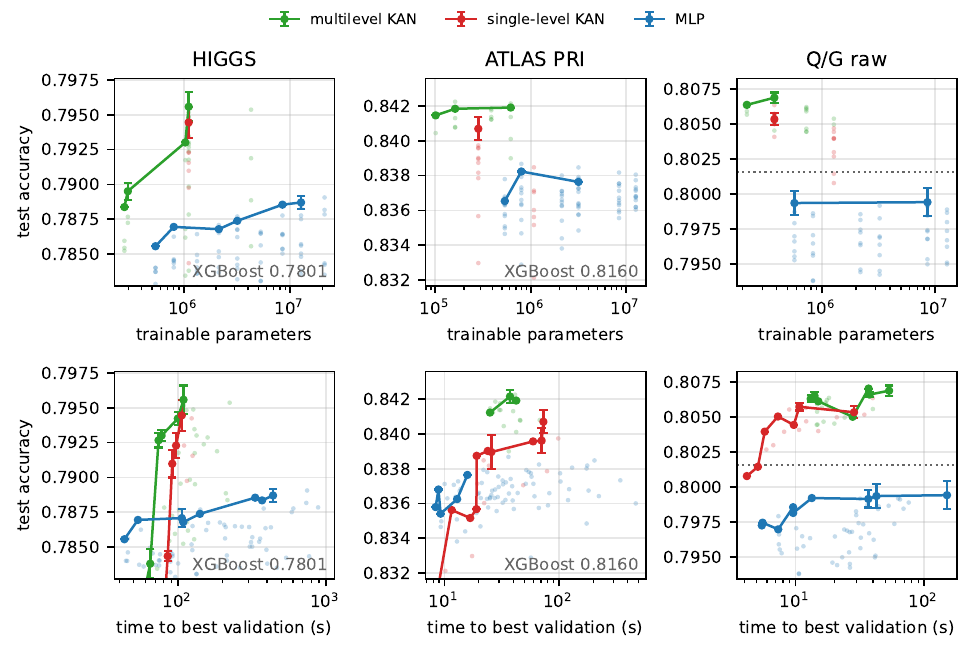}
\caption{Test accuracy against the trainable parameters of the reported model (top) and against
the time to the best validation epoch (bottom) on HIGGS, ATLAS primitive and Q/G raw. Faint
points are all configurations of the tuning grids (seed means); the lines join the configurations
of each family that validate better than every configuration of the family with fewer parameters,
or with a shorter time, with error bars of one standard deviation over the seeds where a
configuration has several. The dotted
line, or the number where it lies below the axis, is the best XGBoost model.}
\label{fig:cost}
\end{figure}

The KAN typically reaches its accuracy at a lower cost than the MLP. With the compiled evaluation of
\Cref{sec:method:implementation}, an epoch of 1M rows takes 0.57~s for a KAN $[192]^3$ (1.1M
parameters) against 0.63~s for an MLP $[1024]^3$ (2.1M), and the accuracy of the KAN saturates at
a width of 96 to 192. The accuracy of the MLP, in contrast, rises little and slowly with its size
(see \Cref{tab:size}). From $[512]^3$ (0.54M parameters) to $[2048]^4$ (12.6M), it rises by $0.0031$
on HIGGS, by at most $0.0017$ on the other sets, and on several not at all. A KAN $[96]^3$, with
0.16M to 0.38M parameters, is more accurate than every MLP in the table on HIGGS, HEPMASS, ATLAS,
ATLAS primitive and Q/G raw, and ties on SUSY; on HIGGS the KAN reaches $0.7895$, the accuracy of the
best MLP, at $2.3\%$ of the MLP's size. On the derived features the MLP holds its own at every size, and on
the EFPs even the MLP $[512]^3$ leads every KAN by $0.003$. Because the last gains of the MLP come
from its largest networks, the tuned MLP is often a $[2048]^4$ network of 12.6M parameters, which
takes 2.9~s per epoch on HIGGS, averaged over its run, against 0.55~s for the KAN averaged over
all its levels.

In wall-clock time the KAN reaches the score of the MLP 3.3 to 11.5 times sooner on the tables
where it leads by the largest margins (HIGGS, HIGGS low, HEPMASS low, ATLAS primitive and Q/G raw,
\Cref{tab:cost}); on HIGGS it reaches the final validation accuracy of the MLP after 71~s, which
the MLP itself reaches after 440~s. \Cref{fig:convergence} extends this comparison to every
target. Of the four sets in the figure on which the KAN reaches the final MLP score, HEPMASS is
the only one where it is slower, by 19\% in error and 14\% in loss; on HIGGS, ATLAS primitive and
Q/G raw it takes 6--15\% of the wall-clock time of the MLP. On SUSY the KAN ends just short of the
final MLP score, and on the EFPs well short of it. On datasets where the KAN leads by less, the
cost is mixed. On HEPMASS the selected MLP $[512]^4$ is smaller (0.80M parameters) and reaches its
best in 47~s, against 90~s for the KAN to its own best, $0.0018$ higher; on ATLAS with all features the MLP reaches its best after
8~s. On the ties and losses the MLP is of similar size and often faster, except on the EFPs, where
the selected MLP has 12.7M parameters and trains for 1124~s, against 105~s for the less accurate
KAN.

\Cref{fig:cost} tests whether these comparisons depend on the configurations we selected. It
shows every configuration of the hyperparameter tuning grids on HIGGS, ATLAS primitive and Q/G raw (36, 19 and 20
configurations for the multilevel KAN, against 86, 76 and 52 for the MLP), together with the \emph{front} of each
family. We define the front as configurations that validate better than every configuration of the same family with
fewer parameters (top) or a shorter time to its best epoch (bottom). Read at a given value on the
horizontal axis, the front is the best accuracy that a family reaches within that budget of
parameters or time. In parameters, the front of the KAN lies above that of the MLP at every budget.
On ATLAS primitive and Q/G raw every KAN configuration we ran, from 0.1M parameters on, is more
accurate than every MLP configuration, up to 8M to 13M parameters. On HIGGS half of the KAN
configurations beat the best MLP; the others are the penalty ablations of
\Cref{sec:results:penalty}, a piecewise-linear basis ($p=1$), and learning rates at the ends of the grid.
In time, the MLP has configurations that end sooner than any KAN, below about 70~s on HIGGS, 25~s
on ATLAS primitive and 13~s on Q/G raw, but they stop early at a lower accuracy; beyond these
times the front of the KAN lies above. The single-level KAN lies between the two fronts, except at
the shortest times on HIGGS and ATLAS primitive, and XGBoost lies below both networks except on
Q/G raw, where it lies between them.

\subsection{Multilevel against single-level training}
\label{sec:results:multilevel}

\citet{southworth2026multilevel} showed that multilevel training improves accuracy and reduces
training time for physics-informed KANs and function regression. Here, we find that multilevel
training primarily adds robustness rather than accuracy. The multilevel KAN is at least as
accurate as the single-level KAN on 15 of the 18 tables of \Cref{tab:main}. Its gain grows
as the penalty weakens: paired by seed on HIGGS, it leads by $0.0011$ (4 of 5 pairs) at the best
weight $\lambda = 3 \cdot 10^{-3}$, by $0.0029$ (5 of 5) at $10^{-3}$ and by $0.0082$ at $\lambda
= 0$, and it changes by $0.0004$ between the two best weights, against $0.0021$ for the
single-level KAN (\Cref{tab:penalty}). The coarse levels fix the smooth part of every edge function
before the fine grid can add more curvature: without the penalty, the multilevel KAN enters the finest
grid with $P \approx 12$, whereas the single-level KAN has $P \approx 430$ after its first epoch.
The hierarchy also naturally selects the grid, since the reported model is the best state over all levels.
On Microsoft at small $\lambda$ the best state lies on $N_K = 3$ in every seed, and the multilevel
KAN varies by $0.0008$ RMSE over $\lambda = 10^{-3}$ to $0.1$, while the single-level KAN needs
$\lambda = 0.1$ and is $0.005$ worse at $10^{-3}$. Across seeds the multilevel KAN reaches the top
band more reliably, a validation accuracy of at least $0.7950$ on HIGGS in 4 of 5 seeds against 1 of 5 for single level, and
$0.8049$ on SUSY in 3 of 3 against at most 1 of 3 for single. The coarse levels add no cost: the epoch time of
the KAN is nearly constant in $N_K$ (\Cref{sec:method:implementation}), and at their best weights
the two variants train for the same number of epochs and reach every validation target in approximately the same time.

\section{Conclusions}
\label{sec:conclusions}

We compare Kolmogorov--Arnold networks with MLPs and XGBoost on tabular data, with every family
tuned on validation data over its size, learning rate and regularization, on tables of up to ten
million rows. The KAN is regularized by the integrated squared second derivative of
every edge function, and this penalty is what lets it surpass the MLP. On full HIGGS, the
penalized KAN reaches a test accuracy of $0.7956$, against $0.7887$ for the best of a large grid
of tuned MLPs, $0.7801$ for tuned XGBoost and $0.7899$ reported for NODE \citep{popov2020neural}. Without the penalty it finishes below the MLP, by overfitting on a small subsample and by
stalling in a high-curvature fit on the full data; with it, one small grid of penalty weights
serves every width, dataset and level of the hierarchy.

More broadly, where the penalized KAN wins depends on the representation of the inputs. In each of the five datasets that come in matched versions, describing the same events by raw measurements or by
features derived from them, the lead of the KAN over the MLP is larger on the raw measurements and vanishes or reverses on the derived features. On
HIGGS, the KAN reaches $0.7943$ from the 21 raw features alone, above the MLP given all 28, and
on ATLAS and Q/G, whose derived features are a separate description of the events, the KAN on the
raw features is more accurate than every model on the derived ones. A synthetic control with a
known smooth target shows the same closing of the gap between networks and trees once the
composition of the raw inputs is supplied as a feature. The KAN ties or loses where the inputs
are already engineered summaries, counts or binary codes, as on the EFPs, Jets, Microsoft and
Covertype.

We believe both findings are due to the compact support of the B-spline basis. A coefficient of an edge
function changes that function on only $p + 1$ knot intervals of one input, so a KAN can fit
sharp structure in one range of a raw measurement without changing its fit elsewhere, whereas a
ReLU unit of an MLP responds on a half-space of all its inputs. Derived features are designed to summarize
much of this structure, which would explain why the advantage of the KAN vanishes on them. The
same locality lets the fine intervals of a refined grid rapidly fit the noise of the training data, as the jump of $P$ from about 12 to 1300 on the finest grid of full HIGGS shows. The
curvature penalty restores the trade-off between fit and smoothness of the classical smoothing
spline. Note, only in the limit $\lambda \to \infty$ does
the penalized KAN become an MLP with sigmoid activations and the same widths; at the selected
weights its edge functions keep their curvature ($P$ near 8 on Higgs-small rather than 0). Note that in
physics-informed training where KANs have outperformed tuned MLPs \citet[e.g.,]{southworth2026multilevel} without penalty, the target is a single noise-free solution, and there is no generalization gap for the penalty to close.

On datasets where the KAN wins by the largest margins, the KAN is also the cheaper model, using 5 to 23 times fewer parameters than the best MLP, and reaching the validation score of that MLP 3 to 12 times sooner in wall-clock time. This speed comes partially from a compiled basis, wherein an epoch of a KAN costs no more than an epoch of an MLP of similar accuracy. Multilevel training adds robustness, making the KAN less sensitive to the penalty weight and more reliable across seeds, at no extra cost.
The numerical embeddings, tuned regularization recipes and parameter-efficient ensembles that improve MLPs on tabular data act on the inputs, the training or the ensemble rather than the architecture. Testing whether their gains compound with those of a penalized KAN remains future work. The KAN loses most on counts, zero-inflated features and
categorical codes, which a uniform grid on the empirical distribution function represents poorly,
and edge functions adapted to discrete inputs may extend the regime in which KANs outperform MLPs.

\subsubsection*{Acknowledgments}
This work was funded in part by the National Nuclear Security Administration Interlab Laboratory Directed Research and Development program under project number 20250861ER.  This research used resources provided by the Darwin testbed at Los Alamos National Laboratory (LANL) which is funded by the Computational Systems and Software Environments subprogram of LANL's Advanced Simulation and Computing program (NNSA/DOE). Los Alamos National Laboratory report number LA-UR-26-31160.

\bibliography{refs}
\bibliographystyle{plainnat}

\appendix
\section{Experimental details}
\label{app:setup}

\subsection{Data}
\label{app:data}

The data are listed in \Cref{tab:datasets}. HIGGS, SUSY and HEPMASS
\citep{baldi2014searching,baldi2016parameterized} are simulated collider events in which a signal
process is to be separated from its background. Each event is described by low-level kinematic
features of the reconstructed objects (transverse momenta, pseudorapidities and azimuthal angles
of leptons and jets, missing transverse energy, $b$-tags) and by high-level features that
physicists derive from them, such as invariant masses of candidate decay products; HEPMASS
in addition takes the mass of the hypothetical particle as an input. The ATLAS data are the
events of the Higgs boson machine learning challenge \citep{adam2015higgs}, $H \to \tau\tau$
against its backgrounds from the full ATLAS detector simulation, with 17 primitive and 13 derived
features; we keep the value $-999$ that marks undefined features and score accuracy, without the
event weights of the challenge. The quark and gluon jets (Q/G) are 2M Pythia jets with
transverse momenta of 500 to 550~GeV \citep{komiske2018energy, komiske2019qgdata}. Their raw version gives the momentum fraction, rapidity and azimuth, relative to the jet axis, of the 30 hardest constituents (zero-padded), and their engineered version gives the multiplicity, mass over momentum, girth and $p_T^D$ of the jet and its 53 nonconstant connected energy flow polynomials (EFPs) of degree up to five, drawn from a complete linear basis of infrared- and collinear-safe observables \citep{komiske2017energy}. For
HIGGS, HEPMASS and SUSY, the raw and derived columns are subsets of the same table (``low'' and
``high'' below); for ATLAS and Q/G they are separate tables of the same events.

The remaining four datasets lie outside this pattern. SDSS is photometric redshift regression of
2.6M galaxies with spectroscopic redshifts in the seventeenth data release of the Sloan Digital
Sky Survey \citep{abdurrouf2022seventeenth}, from 5 PSF and 5 model magnitudes. Covertype
\citep{blackard1999comparative} and Microsoft (MSLR-WEB10K, \citet{qin2013introducing}) are taken
with the splits of \citet{gorishniy2021revisiting}; Covertype mixes cartographic measurements with
binary indicators of wilderness area and soil type, and Microsoft is regression of the relevance
label of query--document pairs, scored by root-mean-square error (RMSE). Jets are the 16
high-level substructure features of the hls4ml jet-tagging data \citep{duarte2018fast, pierini2020hls4ml}, in five
classes (gluon, light quark, $W$, $Z$, top).

\subsection{Baselines and tuning}
\label{app:baselines}

The MLP has ReLU activations and the default PyTorch initialization, and takes the
quantile-normal features (\Cref{sec:method:kan}). It is trained with Adam \citep{kingma2015adam},
or AdamW \citep{loshchilov2019decoupled} when weight decay is used, on a single level with the same
WSD schedule, finest-level stall test, final decay, checkpoint and budget of 300 epochs as the KAN.
We tune it over depth (3, 4 and, on HIGGS and Covertype, 6 hidden layers), width (512, 1024 and
2048), learning rate, and regularization by dropout \citep{srivastava2014dropout} (0.1 to 0.4) or
weight decay ($10^{-4}$). On jets, whose 16 features may call for smaller networks, the grid
extends down to width 40 and to the $[64, 32, 32]$ MLP of \citet{duarte2018fast}. Where
\citet{gorishniy2021revisiting} publish a tuned MLP for the same split (Covertype and Microsoft),
we also rerun it in our code at its own and at higher learning rates; on Microsoft it is the best
MLP. An MLP with the piecewise-linear encoding of \citet{gorishniy2022on} lost to the plain MLP by
0.0056 test accuracy on full HIGGS, and we did not pursue it further. We tune the KAN over the
width ($[96]^3$ and $[192]^3$, $[384]^3$ on HIGGS and Covertype, and $[8]^3$ to $[192]^3$ on
jets), the learning rate and the penalty weight $\lambda \in \{10^{-3}, 3 \cdot 10^{-3},
10^{-2}\}$, extended to $3 \cdot 10^{-2}$ on Covertype, $0.1$ to $1$ on Microsoft and $10^{-4}$ on
SDSS, where the best $\lambda$ was at an end of the default range. The GBDT is XGBoost
\citep{chen2016xgboost} with histogram splits on the untransformed features, early stopping after
100 rounds without improvement of the validation loss, and at most $10^4$ trees, tuned over the
depth (6 to 14), the learning rate (0.02 to 0.1), column subsampling, $L_1$ regularization and the
minimum child weight, with the grid adapted to each dataset (\Cref{app:settings}).

\subsection{Protocol and timing}
\label{app:protocol}

The test split is used only to report. For each dataset and family, the grid is run at one to
three seeds, and the best configurations on validation, at least two per family, are run up to
five seeds (three on Microsoft), among which the reported configuration is selected
(\Cref{sec:results:setup}). When the best learning rate lay at an end of its grid, the next value
out was a factor of two away, and the largest MLP learning rate we used is $1.6 \cdot 10^{-2}$. The GBDT is deterministic up to row
subsampling, and we report it at seed 0. On HIGGS and its column subsets, every family uses the
coarse-level decay on the final level as well and stops when it ends; the longer final decay and
the tail were adopted later, and on Covertype they improved the test accuracy of the KAN and the
MLP by at most 0.0007 without changing their ranking. The rows of an epoch are drawn from one
random permutation of the training set. On the training sets of more than a million rows, an
epoch is a virtual epoch of $10^6$ rows, so the stall tests and the budgets count virtual epochs.
The batch size is 8192 on these sets, 4096 on Microsoft and 2048 on the others, and the learning
rates we report are those at that batch size.

Each network run uses one GPU (half an AMD MI250), with PyTorch 2.9.1 and ROCm 7.1;
XGBoost runs on the CPU cores of the same nodes. The times we report are those of the training and
validation passes. An untimed warmup before each level runs every tensor shape of the level once,
so the compile time of the basis is excluded; the warmup takes no optimizer step and restores the
random state, so it does not change the run.

\section{Final settings}
\label{app:settings}

\Cref{tab:settings} lists the reported configuration of each family on each dataset, the ones
scored in \Cref{tab:main}. Every KAN uses the initialization of \Cref{sec:method:kan} and the
schedule of \Cref{sec:method:multilevel}, with the exceptions in the final decay noted in
\Cref{app:protocol}, and every MLP uses the same schedule on a single level. The batch size is
that of \Cref{app:protocol} for every network except the published MLP on Microsoft.

\begin{table}[!htb]
\centering
\caption{Reported configurations. A KAN of width $w$ is $[w]^3$; an MLP of width $w$ and depth
$d$ is $[w]^d$. Learning rates (lr) and penalty weights $\lambda$ of the networks are in units of
$10^{-3}$. The MLP is regularized by weight decay $10^{-4}$ (wd), dropout (do) or neither
(--). XGBoost uses a minimum child weight of 1 unless noted.}
\label{tab:settings}
\small
\setlength{\tabcolsep}{3.5pt}
\begin{tabular}{l ccc ccc cccc cc}
\toprule
& \multicolumn{3}{c}{\code{kan\_ml}} & \multicolumn{3}{c}{\code{kan\_single}}
& \multicolumn{4}{c}{MLP} & \multicolumn{2}{c}{XGBoost} \\
\cmidrule(lr){2-4} \cmidrule(lr){5-7} \cmidrule(lr){8-11} \cmidrule(lr){12-13}
Dataset & $w$ & lr & $\lambda$ & $w$ & lr & $\lambda$ & $w$ & $d$ & lr & reg. & depth & lr \\
\midrule
HIGGS          & 192 & 1.5   & 3  & 192 & 1.5   & 3  & 2048 & 4 & 2    & wd     & 14 & 0.05 \\
HIGGS low      & 192 & 1.5   & 3  & 192 & 1.5   & 3  & 2048 & 4 & 2    & wd     & 14 & 0.05 \\
HIGGS high     & 192 & 1.5   & 3  & 192 & 1.5   & 3  & 2048 & 4 & 2    & wd     & 14 & 0.05 \\
HEPMASS        & 192 & 1.5   & 3  & 192 & 3     & 3  & 512  & 4 & 8    & wd     & 10 & 0.05 \\
HEPMASS low    & 192 & 1.5   & 3  & 192 & 3     & 3  & 2048 & 4 & 4    & wd     & 10 & 0.05 \\
HEPMASS high   & 192 & 1.5   & 3  & 192 & 3     & 3  & 2048 & 4 & 4    & wd     & 10 & 0.05 \\
SUSY           & 192 & 1.5   & 10 & 96  & 1.5   & 1  & 512  & 4 & 4    & wd     & 10 & 0.1  \\
SUSY low       & 192 & 1.5   & 10 & 96  & 1.5   & 1  & 1024 & 3 & 2    & wd     & 10 & 0.1  \\
SUSY high      & 192 & 1.5   & 10 & 96  & 1.5   & 1  & 1024 & 3 & 2    & wd     & 10 & 0.1  \\
ATLAS          & 192 & 1.5   & 10 & 96  & 0.375 & 10 & 1024 & 3 & 1    & do 0.1 & 8  & 0.05 \\
ATLAS primitive& 192 & 3     & 10 & 96  & 0.75  & 10 & 1024 & 4 & 4    & do 0.1 & 8  & 0.05 \\
ATLAS derived  & 96  & 0.375 & 10 & 96  & 3     & 10 & 512  & 3 & 0.25 & do 0.1 & 8$^a$ & 0.02 \\
Q/G raw        & 96  & 0.375 & 10 & 96  & 1.5   & 10 & 2048 & 3 & 16   & --     & 8  & 0.05 \\
Q/G EFP        & 192 & 1.5   & 3  & 96  & 6     & 1  & 2048 & 4 & 4    & wd     & 6$^a$  & 0.02 \\
\midrule
SDSS           & 96  & 0.75  & 1  & 96  & 0.375 & 1  & 512  & 3 & 0.5  & --     & 12 & 0.05 \\
Covertype      & 384 & 0.75  & 30 & 384 & 0.75  & 30 & 1024 & 3 & 2    & do 0.2 & 12 & 0.05 \\
Microsoft      & 96  & 0.25  & 300& 96  & 0.25  & 300& \multicolumn{4}{c}{published$^b$} & 10$^c$ & 0.0087 \\
Jets           & 96  & 1.5   & 1  & 16  & 1.5   & 1  & 256  & 3 & 0.5  & do 0.1 & 8  & 0.1  \\
\bottomrule
\end{tabular}

\vspace{2pt}
\begin{minipage}{\linewidth}\footnotesize
$^a$ Minimum child weight 10.
$^b$ The tuned MLP of \citet{gorishniy2021revisiting}, $[916, 247]$ with dropout 0.415 and weight
decay $1.5 \cdot 10^{-5}$, at batch size 1024 and learning rate $0.246 \cdot 10^{-3}$, four times
its published value.
$^c$ The tuned XGBoost of \citet{gorishniy2021revisiting}: row subsampling 0.861, column
subsampling 0.914 per tree and 0.706 per level, minimum child weight 5.35.
\end{minipage}
\end{table}

\section{Synthetic control}
\label{app:synth}

To test whether the comparison of \Cref{sec:results:accuracy} follows from the representation of
the inputs, we generate events with a known smooth target. Each event has two massless objects
with transverse momenta $p_T = 20 + \mathrm{Exp}(40)$~GeV, pseudorapidities uniform on
$[-2.5, 2.5]$ and azimuthal angles uniform on $[-\pi, \pi)$, ordered by $p_T$. The label is drawn
with probability
\begin{equation*}
  \Pr(y = 1 \mid x) = \sigma\!\left(\frac{w - \lvert \log(m / m_0) \rvert}{s}\right),
  \qquad m^2 = 2 p_{T,1} p_{T,2} \bigl(\cosh(\eta_1 - \eta_2) - \cos(\phi_1 - \phi_2)\bigr),
\end{equation*}
a soft window in the log invariant mass, with $m_0 = 115.8$~GeV, $w = 0.498$ and $s = 0.03$, for
which the Bayes accuracy is $0.965$. The raw version (\code{synth\_raw}) gives the six kinematic
features, the engineered version (\code{synth\_mass}) adds $m$. Both have 2M training, 200k
validation and 200k test rows, and are tuned on the same grids as the other datasets, at one
seed.

\begin{table}[!htb]
\centering
\caption{Test accuracy on the synthetic control, one seed. The Bayes accuracy is $0.965$.}
\label{tab:synth}
\small
\begin{tabular}{lcccc}
\toprule
Version & \code{kan\_ml} & \code{kan\_single} & MLP & XGBoost \\
\midrule
raw ($p_T, \eta, \phi$ of two objects) & 0.9646 & \textbf{0.9648} & 0.9645 & 0.9590 \\
with the mass $m$ & 0.9651 & 0.9651 & 0.9650 & \textbf{0.9652} \\
\bottomrule
\end{tabular}
\end{table}

On the raw features, the three networks come within $0.0005$ of the Bayes accuracy and XGBoost
falls $0.006$ below it (\Cref{tab:synth}). Given the mass, all four models reach the Bayes
accuracy. As on the matched collider datasets, the gap between the networks and the trees lies in
learning the composition of the raw kinematics, and it closes when the composition is supplied as
a feature. With two objects and one composition, the task is simple enough that every network
learns it, so the networks tie.

\end{document}